\documentclass[12pt,letterpaper]{article}
\usepackage[margin=1in]{geometry}
\usepackage[T1]{fontenc}
\usepackage{microtype}
\usepackage{amsmath,amssymb,amsthm,mathtools}
\usepackage[sc,osf]{mathpazo}
\usepackage{dsfont}
\usepackage[round,authoryear]{natbib}
\usepackage{booktabs,array,graphicx,etoolbox,placeins,xcolor}
\usepackage[hidelinks]{hyperref}
\usepackage{pgfplots}
\usepgfplotslibrary{fillbetween}
\pgfplotsset{compat=1.18}
\definecolor{ink}{HTML}{183144}
\definecolor{accent}{HTML}{00685D}
\definecolor{rust}{HTML}{A54625}
\pgfplotsset{bench/.style={
 axis lines*=left,axis line style={black!50},tick align=outside,
 tick style={black!40},tick label style={font=\footnotesize},
 label style={font=\footnotesize},title style={font=\small},
 ymajorgrids=true,grid style={black!10},scaled ticks=false,clip mode=individual,
 /pgf/number format/1000 sep={},/pgf/number format/assume math mode=true}}
\newcommand{\E}{\mathds{E}}
\newcommand{\pr}{\mathds{P}}
\newcommand{\ind}{\mathds{1}}
\DeclareMathOperator{\Var}{Var}
\DeclareMathOperator{\kl}{kl}
\DeclareMathOperator{\av}{avg}
\newcommand{\pask}{\ensuremath{\mathrm{pass@}k}}
\newcommand{\dhat}{\widehat{\Delta}_k}
\newcommand{\I}{\mathsf{I}}
\newcommand{\C}{\mathsf{C}}
\newcommand{\M}{\mathsf{M}}
\newcommand{\UseLiningFigures}{\renewcommand{\rmdefault}{pplx}\fontfamily{pplx}\selectfont}
\AtBeginEnvironment{table}{\UseLiningFigures\setlength{\belowcaptionskip}{5pt}}
\AtBeginEnvironment{thebibliography}{\small\raggedright}
\AtBeginEnvironment{tabular}{\UseLiningFigures}
\newtheorem{theorem}{Theorem}[section]
\newtheorem{proposition}[theorem]{Proposition}

\newtheorem{lemma}[theorem]{Lemma}
\numberwithin{equation}{section}
\newcommand{\PaperTitle}{Finite-Sample Inference for Pass@k Differences on Fixed Language Model Benchmarks}
\newcommand{\PaperAuthor}{Yen-hsuan Tseng}
\title{\vspace{-1.3cm}{\fontsize{22}{27}\selectfont Finite-Sample Inference for Pass@$k$ Differences\\on Fixed Language Model Benchmarks}}
\author{\PaperAuthor}
\date{December 16, 2026\quad $\cdot$\quad Working paper 1.4.1}
\hypersetup{pdftitle={\PaperTitle},pdfauthor={\PaperAuthor},pdfsubject={Fixed-benchmark inference for repeated binary evaluations}}
\begin{document}
\maketitle
\begin{abstract}
We compare two language models on a fixed set of questions. Each model makes $R$ independent attempts per question. For every $1\le k\le R$, we give a finite-sample confidence interval for the difference in average probabilities of solving a question in $k$ attempts. Fractional weights let us use every subset of attempts without rounding $R/k$ down. The variance of a binary $k$-attempt score admits an unbiased estimate exactly when $2k\le R$. For larger $k$, we bound the effect of overlap by counting questions solved exactly once. The resulting intervals use only success counts under independent model runs. For paired draws, one additional count per question recovers the interval based on the full pairs. We give separate bounds for lost pairings and for arbitrary dependence between runs. On 1,060 public mathematics questions with 128 attempts per model, simultaneous 95\% lower bounds are positive at budgets 1 through 10 under independent runs and 1 through 8 under arbitrary cross-model dependence. Neither band establishes a loss at larger budgets.
\end{abstract}

\section{What did the evaluation record?}\label{sec:intro}

Two models each solve 500 of the same 1,000 questions on a single attempt. Did they solve the same 500? If so, we observed no disagreement. If they solved complementary halves, we observed 1,000 disagreements. With independent runs, our single-attempt 95\% interval for the difference is 0.82 percentage points wide in the first case and 18.29 points wide in the second (Section~\ref{sec:one}).

Now give each model 128 attempts per question. Keep just the number of successes on each question. We can compute the usual \pask{} estimate for every budget from 1 to 128. Can we also reconstruct its uncertainty?

We study the uncertainty from drawing new answers to the same questions. Differences in difficulty can be large even when individual outcomes are nearly certain. We pool the variation from one attempt to the next on each question. Our intervals exclude the additional uncertainty of sampling new questions.

\citet[Table~7 and Section~10]{ye2026variance} gives simultaneous inference for many functionals of one model on a fixed benchmark. For two models one can subtract separate regions with a Bonferroni adjustment. Ye poses the construction of a paired region with width theory as an open problem. We construct an interval directly for a specified difference, a distinction discussed in \citet[Supplement~S12.3]{ye2026variance}.

The answer to the recording question depends on how the attempts were generated. Independent model runs leave everything we need in the counts. For independent pairs of draws we also need the number of joint failures on each question. Without it we can still obtain the widest interval over all compatible pairings. A fourth calculation permits arbitrary dependence between the two runs. All four require independence within each model's run as specified in Section~\ref{sec:model}.

The variance calculation changes halfway through the list of budgets. Two disjoint sets of $k$ attempts reveal how much a pass indicator varies, but at $k=65$ they no longer fit in 128 draws. Consider the last budget first. If a single draw succeeds with probability $p$ and $c$ of the $R$ draws succeed, the variance of the full-budget pass indicator satisfies
\begin{equation}\label{eq:last}
 (1-p)^R\{1-(1-p)^R\}\ \le\ Rp(1-p)^{R-1}=\pr(c=1).
\end{equation}
An item solved once and an item solved 100 times receive the same full-budget score. Only the first contributes to an empirical count of singleton successes. We show how much of this correction to use at every intermediate budget and how to preserve the dependence inside a pair of attempts.

Section~\ref{sec:model} gives the calculation from a count table. Sections~\ref{sec:var} and \ref{sec:paired} explain the variance bound and the role of pairing. Section~\ref{sec:experiments} examines finite examples and the public counts. The accompanying program implements the intervals without simulation or numerical optimization over mixing distributions.

\section{Intervals from counts}\label{sec:model}

\subsection{Target and sampling assumptions}
For each of $m\ge1$ fixed questions $j$ and each model $a\in\{A,B\}$, let $X_{jra}$ be the binary score of attempt $r=1,\ldots,R$. Within a model the $mR$ scores are mutually independent, with $\pr(X_{jra}=1)=p_{ja}$ constant across attempts on question $j$. We place no restrictions on how the $p_{ja}$ vary across questions. The two models are evaluated on the same list with equal weights. Write $c_{ja}=\sum_r X_{jra}$, $u_{ja}=R-c_{ja}$ and $x_{ja}=1-p_{ja}$. For a fixed integer $1\le k\le R$ the target and estimator are
\begin{align}
 \Delta_k &= \frac{1}{m}\sum_{j=1}^m \{(1-x_{jB}^k)-(1-x_{jA}^k)\}
           =\frac{1}{m}\sum_{j=1}^m (x_{jA}^k-x_{jB}^k),\label{eq:target}\\
 \dhat &= \frac{1}{m}\sum_{j=1}^m \{f_k(u_{jA})-f_k(u_{jB})\},\qquad
 f_\ell(u)=\frac{\binom{u}{\ell}}{\binom{R}{\ell}}.\label{eq:est}
\end{align}
We set $\binom{u}{\ell}=0$ for $u<\ell$. The contrast is model $B$ minus model $A$ in probability of at least one success. At $k=1$ it is the difference in mean accuracy. The statistic $f_k(u)$ averages the all-failure indicator over every set of $k$ draws, so its expectation is $x^k$ \citep{chen2021evaluating}. Three sampling assumptions lead to the same point estimate.

\begin{description}\setlength{\itemsep}{3pt}
\item[Independent runs ($\I$).] The two full arrays are independent.
\item[Paired draws ($\C$).] The $mR$ pairs $(X_{jrA},X_{jrB})$ are independent. The joint law may vary with $j$ but is constant in $r$ for each $j$. Dependence within a pair is unrestricted. When available, record $w_j$, the number of pairs in which both models fail.
\item[Marginal assumptions only ($\M$).] The two arrays may have any joint law with the within-model distributions given above. Even an association between model $A$ on one question and model $B$ on a different question is allowed.
\end{description}

A matched question identifier establishes which prompts were evaluated. A matched draw identifier has a different role. An index created by sorting the two sets of answers after generation cannot establish $\C$. Deleting genuine indices leaves the data-generating law unchanged. Serial dependence, changing success probabilities across attempts, or shared disturbances across questions within a model can violate even $\M$.

\subsection{The calculation}\label{sec:recipe}
Write $(z)_+=\max(z,0)$ and define
\[
 \nu=R/k,\qquad s=\min(2k,R),\qquad t=2k-s .
\]
Two sets of $k$ attempts can cover at most $s$ positions. If they cover $s$, their intersection has size $t$. For a single model with $u$ failures on one question, compute
\begin{equation}\label{eq:single}
 h(u)=\nu\{f_k(u)-f_s(u)\}+\frac{t}{k}\ind\{u=R-1\}.
\end{equation}
Table~\ref{tab:recipe} gives the scale $b$ and the statistic $H$ for the interval. Rows $\C$ and $\C^-$ both assume paired draws. For independent runs or an unknown relationship between runs, \eqref{eq:single} is the only item calculation needed beyond the point estimate.

\begin{table}[ht]
\centering\small
\caption{Which record is available? In each row use $H=\sum_j H_j$. The counts $u,v$ are the numbers of failures for models $A,B$ on question $j$.}\label{tab:recipe}
\setlength{\tabcolsep}{5pt}
\begin{tabular}{@{}llcl@{}}
\toprule
Case & Information retained & $b$ & $H_j$\\
\midrule
$\I$ & Two counts & 1 & $h(u)+h(v)$\\
$\C$ & Two counts and joint failures $w$ & 2 & $h_C(u,v,w)$\\
$\C^-$ & Two counts, pairing lost & 2 & $h_C(u,v,(u+v-R)_+)$\\
$\M$ & Two counts & 2 & $\{h(u)+h(v)\}/2$\\
\bottomrule
\end{tabular}
\end{table}

To define $h_C$, take an ordered pair of subsets $(S,T)$ of $\{1,\ldots,R\}$ uniformly over $|S|=|T|=k$, $|S\cap T|=t$. Given the records on one question, let $G_t(u,v,w)$ be the fraction of these pairs for which $A$ fails everywhere on $S$ and $B$ fails everywhere on $T$. No sets need to be drawn. Formulae~\eqref{eq:disjoint} and \eqref{eq:overlap} below compute the fraction from three integers. Set
\begin{align}
 J(u,v,w)&=\ind\{u=v=w=R-1\},\notag\\
 h_C(u,v,w)&=\frac{h(u)+h(v)}4-\frac{\nu}{2}\{f_k(w)-G_t(u,v,w)\}
                  -\frac{t}{2k}J(u,v,w).\label{eq:c}
\end{align}
The indicator $J$ records whether both models succeeded exactly once and on the same draw. At $k=R$, two single successes on different draws contribute $1/2$ to $H$ under $\C$ with pairs recorded. If they were on the same draw they contribute zero. The observed difference in full-budget scores is zero either way.

For $V,L>0$, let $r(V,L)$ be the unique positive root $z$ of
\begin{equation}\label{eq:bennett}
 (V+z)\log(1+z/V)-z=L ,
\end{equation}
and put $r(0,L)=0$. This scalar inversion is the same for every row.

\begin{theorem}[Fixed-benchmark pass differences]\label{thm:main}
Choose a row of Table~\ref{tab:recipe} justified by the design, an integer $1\le k\le R$ and $0<\alpha<1$ in advance. Set
\[
 L=\log(3/\alpha),\qquad U(H)=H+\sqrt{2HL}+L.
\]
For every fixed probability table and every joint law allowed by the selected row,
\begin{equation}\label{eq:interval}
 \pr\left\{\Delta_k\in
 \left[\dhat-\frac{b\,r(U(H),L)}{m\nu},\
       \dhat+\frac{b\,r(U(H),L)}{m\nu}\right]\cap[-1,1]\right\}\ge 1-\alpha .
\end{equation}
For a fixed list $\mathcal K$ of budgets, replacing $\alpha$ by $\alpha/|\mathcal K|$ at each budget gives simultaneous coverage at least $1-\alpha$.
\end{theorem}

The simultaneous statement follows by a union bound and allows the same attempts to be reused at every budget. The guarantees concern repeated generation at fixed $R$. They do not justify stopping generation when the interval first excludes zero.

At $k=1$ and $R\ge2$, $h(R-c)=c(R-c)/(R-1)$ is $R$ times the sample variance of the scores. The recorded-pair row uses $R/4$ times the sample variance of the signed differences. At $R=1$ the theorem still applies. Now $h(R-c)=c$ counts successes, whereas $h_C$ is one quarter of the disagreement indicator. Section~\ref{sec:one} uses disagreement directly.

\section{A variance bound from single successes}\label{sec:var}

\subsection{What can be estimated without bias?}
Consider one question and one model. For a set $S$ of $k$ indices let $F(S)$ indicate that all scores in $S$ are zero. Its variance is $\sigma^2=x^k(1-x^k)$, where $x=1-p$. We will use $\nu \sigma^2$ to bound fluctuations of $\nu f_k(u)$. It is important to distinguish this comparison variance from the actual variance of an average over overlapping sets.

\begin{proposition}\label{prop:threshold}
An unbiased estimate of $\sigma^2$ from the $R$ draws, valid for every $p$, exists exactly when $2k\le R$. The same threshold holds for unbiased estimation of $\Var(f_k(u))$. For every $k\le R$,
\begin{equation}\label{eq:meanH}
 \E h(u)\ge \nu \sigma^2 ,
\end{equation}
with equality throughout the parameter space when $2k\le R$. For $2k>R$, the coefficient $t/k$ in \eqref{eq:single} is the smallest multiplier of the singleton indicator that makes \eqref{eq:meanH} hold with the first term unchanged.
\end{proposition}

\begin{proof}
The expectation of any statistic of the $R$ binary draws is a polynomial in $x$ of degree at most $R$. Both target variances contain $-x^{2k}$. The remaining term is $x^k$ in the first case and $\E[f_k(u)^2]$ in the second. When $2k>R$, neither term can cancel the highest power. When $2k\le R$, subtract $f_{2k}(u)$ from $f_k(u)$ or $f_k(u)^2$, respectively. These differences have the required expectations.

Since $\E f_s(u)=x^s$, the shortfall in the expectation of the first term of \eqref{eq:single} relative to $\nu \sigma^2$ is $\nu x^s(1-x^t)$. It vanishes for $t=0$. Otherwise $s=R$ and
\[
 \nu x^R(1-x^t)\le \nu t(1-x)x^{R-1}
          =\frac{t}{k}\pr(c=1).
\]
Dividing the shortfall by $\pr(c=1)$ and letting $x\uparrow1$ gives $t/k$. Thus any smaller coefficient fails near zero success probability.
\end{proof}

The bound can be loose for two reasons. At $R=4$, $k=2$ and $p=1/2$, $h$ is unbiased for $\nu\sigma^2$, yet $\Var(f_k(u))=7/96$ is below $\sigma^2/\nu=3/32$. At $k=R$ these variances coincide, but \eqref{eq:meanH} can be strict. With $R=k=128$, the ratio $\E h(u)/\sigma^2$ is 1.39 at the variance maximum $x^{128}=1/2$ and 5.24 at $p=5/128$, where $\sigma^2$ is only 0.0061.

\subsection{Two uses of fractional weights}\label{sec:two}
We first give the argument for independent runs and for $\M$. Section~\ref{sec:paired} supplies the remaining step for pairs. Consider one group of $R$ independent, identically distributed observations. Let $Z(S)\in[0,1]$ use the same symmetric function on every set of $k$ observations. Write $\widehat q=\av_S Z(S)$, $q=\E Z(S)$ and $\sigma^2=\Var(Z(S))$. For the single-model calculation $Z(S)=F(S)$.

The following product inequality is the regular case of the generalized H\"older inequality of \citet{finner1992} used for fractional matchings by \citet[Lemma~4]{wang2017}. Suppose each independent coordinate occurs in exactly $d$ sets $e$, counted with multiplicity, and $g_e\ge0$ depends only on coordinates in $e$. Then
\begin{equation}\label{eq:finner}
 \E\prod_e g_e^{1/d}\le\prod_e(\E g_e)^{1/d}.
\end{equation}
Indeed, integrate one coordinate while holding the others fixed. H\"older's inequality with $d$ equal exponents replaces each of the $d$ affected factors by its integral raised to $1/d$. Repeat through the coordinates.

For the $k$-subsets each coordinate occurs $d=\binom{R-1}{k-1}$ times, giving $\binom Rk/d=R/k=\nu$. Taking $g_S=\exp\{\pm\lambda(Z(S)-q)\}$ in \eqref{eq:finner} gives, for $\lambda\ge0$,
\begin{equation}\label{eq:meanmgf}
 \E e^{\pm\lambda\nu(\widehat q-q)}
 \le \big(\E e^{\pm\lambda(Z(S)-q)}\big)^\nu
 \le \exp\{\nu \sigma^2\,\psi(\lambda)\},\qquad
 \psi(\lambda)=e^\lambda-1-\lambda.
\end{equation}
The last step is the exponential bound of \citet{bennett1962probability}. For $y\le1$, the integral remainder in the exponential expansion gives
$e^{\lambda y}\le1+\lambda y+y^2\psi(\lambda)$. Apply it to the centered variable and its negative.

Next let $U$ range over all $s$-subsets. Suppose a symmetric statistic $Y(U)$ satisfies
\[
 0\le Y(U)\le1,\qquad \E Y(U)\ge (s/k)\sigma^2 .
\]
Then $H_*=(R/s)\av_U Y(U)$ obeys, for $\lambda\ge0$,
\begin{equation}\label{eq:varmgf}
 \E e^{-\lambda H_*}
 \le\big(\E e^{-\lambda Y(U)}\big)^{R/s}
 \le\exp\{\nu \sigma^2(e^{-\lambda}-1)\}.
\end{equation}
Use $e^{-\lambda y}\le1+y(e^{-\lambda}-1)$ on $[0,1]$. Since $e^{-\lambda}-1\le0$, a lower bound on $\E Y$ suffices.

For $Z=F$ and $s=2k$, split $U$ uniformly into disjoint $S,T$ of size $k$ and let $Y(U)$ average $(F(S)-F(T))^2$ over these splits. Its expectation is $2\sigma^2$. The overall average of this square is $2\{f_k(u)-f_{2k}(u)\}$, so $H_*=h(u)$. When $s=R<2k$ there is only one $U$. Set $Y(U)=h(u)$. It is zero for $c=0$. For $c\ge1$, $f_k(u)\le(R-k)/R$, giving
\[
 0\le h(u)\le (R-k)/k+t/k=1.
\]
Proposition~\ref{prop:threshold} gives the required expectation. The factor $s/k$ in the expectation converts the exponent $R/s$ into $R/k$.

\subsection{From the two bounds to an interval}\label{sec:combine}
Let $W=m\nu(\dhat-\Delta_k)/b$. We claim that for a deterministic $\mu\ge0$,
\begin{equation}\label{eq:mgfpair}
 \E e^{\pm\lambda W}\le e^{\mu\psi(\lambda)},\qquad
 \E e^{-\lambda H}\le e^{\mu(e^{-\lambda}-1)},\qquad \lambda\ge0.
\end{equation}
Under $\I$, multiply \eqref{eq:meanmgf} and \eqref{eq:varmgf} across independent question--model groups. Take $\mu=\nu\sum_{j,a}\sigma_{ja}^2$, where $\sigma_{ja}^2=x_{ja}^k(1-x_{ja}^k)$. Changing the sign for model $B$ only exchanges the two bounds in \eqref{eq:meanmgf}.

Under $\M$, put $W_a=\nu\sum_j(f_k(u_{ja})-x_{ja}^k)$ and $H_a=\sum_j h(u_{ja})$. Then $W=(W_A-W_B)/2$ and $H=(H_A+H_B)/2$. For instance,
\[
 \E e^{\lambda W}\le
       \big(\E e^{\lambda W_A}\E e^{-\lambda W_B}\big)^{1/2}
\]
by Cauchy--Schwarz. Apply the same argument to the other tail and to $H$. This proves \eqref{eq:mgfpair} with $\mu=\nu\sum_{j,a}\sigma_{ja}^2/2$ and without factoring any expectation across models.

At the fixed true $\mu$, the Chernoff bounds from \eqref{eq:mgfpair} give $\pr\{\pm W>r(\mu,L)\}\le e^{-L}$ for each sign and, for $0\le h<\mu$,
\begin{equation}\label{eq:invert}
 \pr(H\le h)\le\exp\{-D(h,\mu)\},\quad
 D(h,\mu)=\mu-h-h\log(\mu/h),\quad D(0,\mu)=\mu .
\end{equation}
For $h>0$, put $z=\sqrt{2L/h}$. Then $U(h)/h=1+z+z^2/2\le e^z$, so $D(h,U(h))\ge L$. If $\mu>L$, apply \eqref{eq:invert} at the deterministic solution of $U(h)=\mu$. Otherwise $U(H)\ge\mu$ surely. In either case $\pr\{\mu>U(H)\}\le e^{-L}$. Finally,
\begin{equation}\label{eq:inf}
 r(V,L)=\inf_{\lambda>0}\frac{L+V\psi(\lambda)}{\lambda}
\end{equation}
is nondecreasing in $V$. A union bound gives \eqref{eq:interval} without requiring independence of $H$ and $\dhat$.

\section{What one more count buys}\label{sec:paired}

An evaluator can retain the information used below without publishing any individual response. Increment $w_j$ each time both members of a genuine pair fail. Together with the two success counts, $w_j$ reconstructs the $2\times2$ table of paired scores. The same table works for all $k$.

\subsection{Paired draws and the overlap correction}
Under $\C$, a group consists of the $R$ independent pairs on one question. Use the kernel
\[
 Z(S)=\{1+F_A(S)-F_B(S)\}/2 .
\]
The shift and factor of two put $Z$ in $[0,1]$. Let $\sigma_C^2=\Var(Z(S))$. In the notation of Section~\ref{sec:two}, the average of $Z$ on this question is $(1+f_k(u)-f_k(v))/2$. Summing the centered averages over independent questions and multiplying by $\nu$ gives $W$ for $b=2$.

For an observed table, define
\[
 d_C=\tfrac12\av_{S,T}\{Z(S)-Z(T)\}^2,\qquad
 J_C=\tfrac14\big(\ind\{u=R-1\}+\ind\{v=R-1\}-2J(u,v,w)\big),
\]
where the average uses the overlap $t$ in Section~\ref{sec:recipe}. Expanding the square gives
\begin{align}
 4d_C &= f_k(u)-f_s(u)+f_k(v)-f_s(v)
                 -2\{f_k(w)-G_t(u,v,w)\},\label{eq:d}\\
 h_C &=\nu d_C+(t/k)J_C.\label{eq:hc}
\end{align}
In fact the average of $F_A(S)F_B(S)$ is $f_k(w)$, while the average of $F_A(S)F_B(T)$ is $G_t$. This is where the paired record enters.

\begin{lemma}\label{lem:correction}
For one group of paired draws, $\E h_C\ge \nu \sigma_C^2$, with equality for $2k\le R$. Moreover $0\le h_C\le\{h(u)+h(v)\}/2$ on every table.
\end{lemma}

\begin{proof}
Both terms on the right of \eqref{eq:hc} are nonnegative. Applying $(a-b)^2\le2(a^2+b^2)$ to the two changes in failure indicators bounds $d_C$ by the average of its single-model counterparts. The same bound holds for $J_C$ relative to the two singleton indicators. For $t=0$ the sets $S,T$ use independent observations, so $\E d_C=\sigma_C^2$.

Suppose $t>0$. Fix one pair of sets. They cover all $R$ attempts. Call their shared indices $I$ and let $X_I$ be the corresponding score pairs. Conditional on $X_I$, $Z(S)$ and $Z(T)$ are independent with the same conditional mean $g(X_I)$. Hence
\begin{equation}\label{eq:overlapvar}
 \sigma_C^2-\E d_C=\Var(g(X_I)).
\end{equation}
This also holds at $k=R$, when both kernels are determined by $X_I$.

For $i\in I$, replace the score pair at $i$ by $(0,0)$ (two failures). Integrating over the unshared draws defines the resulting mean $g_i^0$ as a function of the remaining shared coordinates even if $(0,0)$ has probability zero. The Efron--Stein inequality gives
\begin{equation}\label{eq:efron}
 \Var(g)\le\sum_{i\in I}\E(g-g_i^0)^2 .
\end{equation}
Reveal the shared pairs in order. Write $\E_i$ for expectation given the pairs revealed through $i$. By independence $(\E_i-\E_{i-1})g=(\E_i-\E_{i-1})(g-g_i^0)$, whose second moment is at most $\E(g-g_i^0)^2$. Sum over the orthogonal differences \citep{efron1981}.

Let $L_a(S,i)$ indicate that model $a$ succeeds at $i$ and nowhere else on $S$. The original $Z(S)$ minus its value after replacement is $(L_B(S,i)-L_A(S,i))/2$. Conditional independence of the unshared draws gives
\[
 4\E(g-g_i^0)^2
   =\E\big[(L_B(S,i)-L_A(S,i))(L_B(T,i)-L_A(T,i))\big].
\]
For either model, $L_a(S,i)L_a(T,i)$ indicates that $i$ is its unique success among \emph{all} $R$ draws. Each cross product is nonnegative and equals one if both models have their unique success at $i$. Subtracting just those joint events gives an upper bound. By exchangeability, its sum over $i\in I$ is $(4t/R)\E J_C$. Combine \eqref{eq:overlapvar} and \eqref{eq:efron}, then multiply by $\nu$.
\end{proof}

To complete Theorem~\ref{thm:main} with the recorded pairs, use \eqref{eq:meanmgf} with $Z$ as above. For $2k\le R$ use the average of $(Z(S)-Z(T))^2$ over disjoint splits in \eqref{eq:varmgf}. Otherwise take $Y=h_C$. Lemma~\ref{lem:correction} and $h\le1$ in this latter case justify both requirements on $Y$. Multiplying across questions proves \eqref{eq:mgfpair} with $\mu=\nu\sum_j \sigma^2_{C,j}$.

\subsection{If the pairing was lost}\label{sec:lost}
The feasible integers for the number of joint failures run from $w_-=(u+v-R)_+$ to $w_+=\min(u,v)$. The next result gives an envelope for this particular interval procedure.

\begin{proposition}\label{prop:envelope}
For fixed $R,k,u,v$, $h_C(u,v,w)$ is nonincreasing in $w$. The union of the intervals \eqref{eq:interval} over all feasible alignments equals the interval obtained by taking $w_-$ on every question. It is contained in the interval under $\M$.
\end{proposition}
\begin{proof}
When $t=0$, count the $i$ joint failures in $S$ conditional on $S$ containing only failures of $A$. The remaining $B$ failures available to $T$ number $v-i$. Thus
\begin{equation}\label{eq:disjoint}
 G_0(u,v,w)=
 \frac{\displaystyle\sum_{i=0}^{\min(w,k)}
       \binom wi\binom{u-w}{k-i}\binom{v-i}k}
      {\displaystyle\binom Rk\binom{R-k}k}.
\end{equation}
Increase $w$ by moving one $B$ failure from outside the $A$ failure set to a position inside that set where $B$ succeeded. For every eligible $S$, the number $i$ can only increase or stay fixed. The number of eligible $T$ therefore cannot increase.

When $t>0$, $S\cup T$ contains every draw. We need $u,v\ge k$ and no simultaneous successes, so $w=u+v-R$. Choose $t$ joint failures for $S\cap T$. The $v-w$ failures unique to $B$ must be in $T\setminus S$. Its remaining $(R-k)-(v-w)=u-k$ places take joint failures. All other draws go into $S\setminus T$. Thus
\begin{equation}\label{eq:overlap}
 G_t(u,v,w)=
 \begin{cases}
 \displaystyle\frac{\binom wt\binom{w-t}{u-k}}{\binom Rk\binom kt},
        & w=u+v-R,\quad \min(u,v)\ge k,\\[5pt]
 0, &\text{otherwise}.
 \end{cases}
\end{equation}
This can be positive only at $w_-$. In either case $G_t$ is nonincreasing, whereas $f_k(w)$ and $J(u,v,w)$ are nondecreasing. Equation~\eqref{eq:c} proves the first assertion. All alignments have the same center, and the radius increases with $H$. The last inclusion follows from Lemma~\ref{lem:correction} because the two scales coincide.
\end{proof}

The true alignment is one of the feasible alignments. The envelope therefore covers whenever the corresponding paired interval covers, proving the remaining row of Theorem~\ref{thm:main}. This reasoning requires the paired design. A coupling between the two full arrays under $\M$ need not decompose into independent pairs. The independent-run interval uses a different scale and need not lie inside the envelope.

\section{Single attempts and method choice}\label{sec:one}

\subsection{A direct use of disagreement}
When $R=1$ the paired record is observable from the two columns. Set $D_j=X_{j1B}-X_{j1A}$, $\bar D=m^{-1}\sum_jD_j$ and $\widehat q=m^{-1}\sum_j D_j^2$. Let $\kl(x,y)$ denote binary relative entropy, with endpoint values defined by limits, and put
\[
 q^+=\max\{q\in[\widehat q,1]:m\kl(\widehat q,q)\le L\}.
\]

\begin{proposition}[Discordance interval]\label{prop:pbd}
Under $\I$ or $\C$ with $R=1$ and the corresponding $b$ in Table~\ref{tab:recipe}, the following interval covers $\Delta_1$ with probability at least $1-\alpha$:
\begin{equation}\label{eq:pbd}
 \left\{\delta\in[-q^+,q^+]:
  |\bar D-\delta|\le\frac b m\,
     r\left(\frac{m(q^+-\delta^2)}{b^2},L\right)\right\}.
\end{equation}
\end{proposition}
\begin{proof}
Let $q=m^{-1}\sum_j\E D_j^2$. The Bernoulli variables $D_j^2$ are independent. Concavity of $\log(1-p+p e^{-\lambda})$ in $p$ bounds the moment generating function of their negative sum by that for $m$ independent Bernoulli trials of mean $q$. Optimizing gives $\pr(q>q^+)\le e^{-L}$ \citep{hoeffding1963probability}. Also $|\Delta_1|\le q$ and
\[
 \sum_j\Var(D_j)=mq-\sum_j(\E D_j)^2\le m(q-\Delta_1^2).
\]
Under $\I$, split each centered difference into two independent centered scores. Under $\C$, keep the centered difference intact. The corresponding absolute bounds are $1$ and $2$. Divide by $b$ and use the two Bennett tails as in Section~\ref{sec:combine}, with the displayed deterministic variance bound. On $q\le q^+$ both constraints in \eqref{eq:pbd} hold outside those tails. Finally the set contains $\bar D$ because $|\bar D|\le\widehat q\le q^+$. It is an interval by concavity and monotonicity of $r$ in $V$ from \eqref{eq:inf}.
\end{proof}

In the opening example, no disagreements give $q^+=1-e^{-L/m}$, so the full width is at most $2L/m$. If the models solve opposite halves, the same marginal scores yield a much larger width. The distinction is visible with one draw. In contrast, under $\I$ the repeated-draw formula \eqref{eq:single} is unchanged by separately permuting the model columns across questions. Its gain comes from within-question replication and a common variance calculation. Only the paired formula \eqref{eq:c} uses joint failures.

\subsection{Simple alternatives and the cost of choosing}\label{sec:cp}
A useful comparator is the two-sided Clopper--Pearson interval \citep{clopper1934use}. For independent Bernoulli trials it covers the average success probability even with heterogeneous rates at confidence levels of at least $1/2$ \citep[Theorem~1.3]{mattner2015confidence}. For $k=1$ let $N=mR$ and $C_a=\sum_jc_{ja}$. Under $\I$, pooling $B$ successes with $A$ failures gives $C_B+N-C_A$ successes in $2N$ trials. Transform the endpoints by $p\mapsto 2p-1$ (pooled CP). With only $\M$, construct an interval for each arm at error $\alpha/2$, then subtract the intervals (two-arm CP). This uses no cross-model independence.

For larger $k$, each arm can be reduced to $\lfloor R/k\rfloor$ disjoint blocks per question. Score a block by whether any of its attempts succeeded. The same two CP calculations apply to these binary scores under the corresponding assumptions. With only counts, place the successes uniformly among the positions independently within each question and model, then use a fixed partition. Under $\I$ this reconstructs the required joint law. Under $\M$ it reconstructs each arm's marginal law, sufficient for two-arm CP. Coverage includes this auxiliary randomization. Theorem~\ref{thm:main} involves no such randomization.

The narrowest method depends on more than the total number of successes. Appendix~\ref{app:width} quantifies that dependence. An independent pilot may guide a choice of method. If several valid intervals for the same target will be examined on the evaluation data, one option is to allocate nonnegative error budgets summing to at most $\alpha$ before seeing the results, omit methods allocated zero, and intersect the rest. This adjustment can cost more than the original difference in widths. It cannot repair an unsupported sampling assumption.

\subsection{Relation to other analyses}
The disjoint squared-difference kernel appears in empirical Bernstein bounds for U-statistics \citep{peel2010,nguyen2019}. Stratified sampling likewise uses within-stratum variances \citep{burgess2021}. In occupancy problems the expected number of singletons bounds the variance of the number of occupied cells \citep[Proposition~3.1]{benhamou2017}.

For binomial counts, \citet[Section~4.2 and Proposition~S1]{ye2026variance} gives a conservative variance bound and the polynomial obstruction for every full-depth tail indicator. At threshold one, Ye's difference of tail frequencies counts the fraction of questions solved once, as in \eqref{eq:last}. At intermediate budgets we use singletons only for the unavoidable overlap. With paired draws we also check whether the two single successes coincide.

\citet{singh2026what} study identification from a population mixture of binomial counts and distinguish that experiment from a fixed labeled table. We stay within the observed depth $R$. The lack of an unbiased variance estimate at $2k>R$ is distinct from nonidentification. The labeled count law still determines every $p_{ja}$ by its mean. In a different approach, \citet{hariri2026dont} use a Dirichlet model to quantify posterior uncertainty about underlying performance. Our target retains the attempt budget and our coverage probability is over repeated draws at fixed success probabilities.

\section{Finite examples and a public benchmark}\label{sec:experiments}

Except where indicated, intervals in this section have nominal coverage 95\%. All widths are full widths. We first use constructed examples where the data-generating law is known. We then apply the same formulae to public counts, for which coverage cannot be checked by observing a single table.

\subsection{Holding both scores fixed}

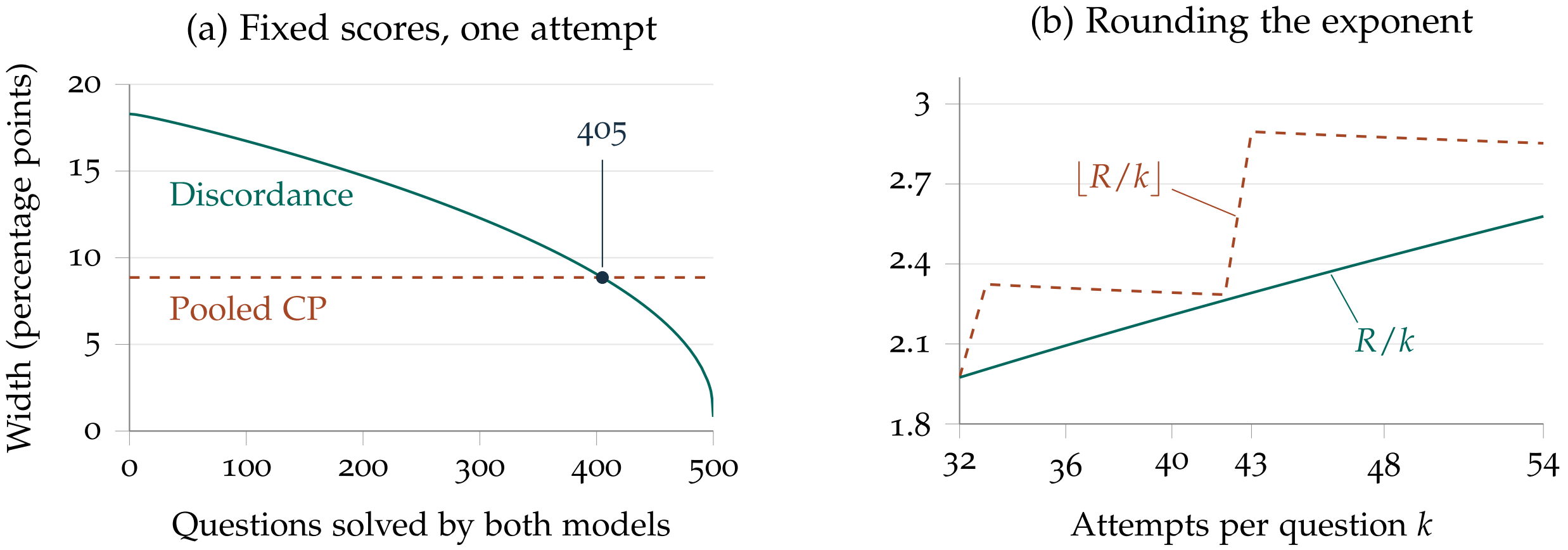
\begin{figure}[t]
\centering
\begin{tikzpicture}
\begin{axis}[bench,width=.465\linewidth,height=5.2cm,
 title={(a) Fixed scores, one attempt},xmin=0,xmax=500,ymin=0,ymax=20,
 xtick={0,100,200,300,400,500},ytick={0,5,10,15,20},
 xlabel={Questions solved by both models},ylabel={Width (percentage points)}]
 \addplot[accent,thick] table[x=q,y=disc] {overlap.dat};
 \addplot[rust,dashed,thick] table[x=q,y=pool] {overlap.dat};
 \addplot[only marks,mark=*,mark size=1.7pt,ink] coordinates {(405,8.85691)};
 \node[anchor=west,accent,font=\footnotesize] at (axis cs:22,13.7) {Discordance};
 \node[anchor=west,rust,font=\footnotesize] at (axis cs:22,7.1) {Pooled CP};
 \draw[ink,thin] (axis cs:405,9.45)--(axis cs:405,15.65);
 \node[ink,font=\footnotesize] at (axis cs:405,17.15) {405};
\end{axis}
\end{tikzpicture}\hfill
\begin{tikzpicture}
\begin{axis}[bench,width=.465\linewidth,height=5.2cm,
 title={(b) Rounding the exponent},xmin=32,xmax=54,ymin=1.8,ymax=3.1,
 xtick={32,36,40,43,48,54},ytick={1.8,2.1,2.4,2.7,3.0},
 xlabel={Attempts per question $k$},unbounded coords=jump]
 \addplot[rust,dashed,thick,restrict x to domain=32:54] table[x=k,y=grid] {budget.dat};
 \addplot[accent,thick,restrict x to domain=32:54] table[x=k,y=width] {budget.dat};
 \node[rust,font=\footnotesize] at (axis cs:38,2.72) {$\lfloor R/k\rfloor$};
 \draw[rust,thin] (axis cs:40,2.68)--(axis cs:42.4,2.58);
 \node[accent,font=\footnotesize] at (axis cs:48,2.11) {$R/k$};
 \draw[accent,thin] (axis cs:47,2.18)--(axis cs:46,2.36);
\end{axis}
\end{tikzpicture}
\caption{Pointwise 95\% widths under $\I$. Left, both models have 500 successes in 1,000 questions. Right, the 1,060 public questions in Section~\ref{sec:public}, with $R=128$. The dashed curve on the right changes only the factor $R/k$ in the variance statistic and the radius. Both curves use all subsets to compute the estimate.}\label{fig:width}
\end{figure}

Return to the two scores of 500 out of 1,000. Let $a$ questions be solved by both models. Then $1{,}000-2a$ are discordant. Under $\I$ the width of \eqref{eq:pbd} decreases from 0.18293 at $a=0$ to 0.00817 at $a=500$. The pooled CP width stays at 0.08860. At $a=404$ the discordance width is 0.08897 and at $405$ it is 0.08857. Moving one success of $B$ to a question already solved by $A$ reverses the ordering. Figure~\ref{fig:width} shows the whole comparison. The one-draw polarization example in \citet[Supplement~S6]{ye2026variance} explains why a marginal success rate alone can hide this structure.

There is a second loss of information if question labels survive but draw labels do not. Consider 1,000 questions with $R=4$ and both models succeeding twice per question. At $k=2$, the estimate is zero. If the same two draws succeed for both models on each question, the recorded-pair interval has width 0.01407. If just the two counts survive, the paired envelope has width 0.11567. Both calculations assume $\C$. The entire change comes from discarding the alignment.

\subsection{Four changed questions}\label{sec:sparse}

Take 100 questions, $R=4$, $k=1$, and independent runs. On 49 questions both models always succeed. On another 49 both always fail. On the remaining two, $A$ always fails and $B$ succeeds with probability 0.12. The gain is 0.0024. Now change four of the joint failures to certain successes for $B$ alone. The gain rises to 0.0424, with no change in the distribution of the two random counts. Table~\ref{tab:sparse} sums over their 25 possible values, weighted by independent $\mathrm{Bin}(4,0.12)$ probabilities.

\begin{table}[ht]
\centering\small
\caption{Accuracy in the two constructed benchmarks. The two coverage probabilities agree for each method. $W_0$ and $W_4$ are expected widths before and after the four changes. The last two columns count tables with a strictly positive lower bound, out of 25 possible tables in each case.}\label{tab:sparse}
\setlength{\tabcolsep}{6pt}
\begin{tabular}{@{}lrrrrr@{}}
\toprule
Method & Coverage & $W_0$ & $W_4$ & Before & After\\
\midrule
Within-question Wald & 0.62783 & 0.00710 & 0.00710 & 19 & 25\\
Theorem~\ref{thm:main}, $\I$ & $1-0.12^8$ & 0.04364 & 0.04364 & 1 & 25\\
Pooled CP & 1 & 0.14087 & 0.14075 & 0 & 0\\
Two-arm CP & 1 & 0.22822 & 0.22800 & 0 & 0\\
Three-way intersection & 1 & 0.05406 & 0.05406 & 0 & 25\\
Directional CP & 1 & 0.02614 & 0.05880 & 0 & 25\\
\bottomrule
\end{tabular}
\end{table}

The Wald calculation uses $\widehat\Delta_1$ plus or minus $z_{0.975}\sqrt{H}/(mR)$ with $H$ from row $\I$. If both random counts are zero, the estimated variance vanishes. This event alone has probability $0.88^8$. The interval in Theorem~\ref{thm:main} misses only when all eight attempts succeed. The three-way intersection uses the theorem, pooled CP and two-arm CP at error $0.05/3$ each. After the change, its smallest lower endpoint is 0.01333. Even the largest lower endpoint of pooled CP is negative.

Directional CP counts wins for $B$ alone and for $A$ alone, then subtracts two CP intervals at error $0.025$ each. The win counts on a question are $u-w$ and $v-w$, so the same three counts as in Table~\ref{tab:recipe} suffice. Here one model has a constant score on each question, fixing $w$ from the margins. Directional CP detects the four changes on every table.

At full budget the ranking can change again. Take $m=1{,}000$ and $k=R=128$. Suppose the models always solve the same 500 questions, $B$ always solves 40 more, and all remaining attempts fail. The interval under $\I$ is $[0.03296,0.04704]$. Pooled and two-arm CP on the single block per question both include zero. Now let both models always solve every question. The width under $\I$ is unchanged at 0.01407, whereas two-arm CP has width 0.00874. Both examples have zero singleton counts. The marginal rates distinguish them.

\subsection{The cost of assuming independent runs}
Take $m=4{,}000$, $R=2$ and $k=1$. Every score of $A$ is an independent fair coin and $B$ receives its complement. Each arm separately has the required product law. Let $Q$ count questions with one success for $A$. Then $Q\sim\mathrm{Bin}(m,1/2)$. Conditional on $Q$, the distribution of $m\widehat\Delta_1$ is that of $2J-(m-Q)$ with $J\sim\mathrm{Bin}(m-Q,1/2)$. The statistics $H$ for $\I$ and $\C$ are $2Q$ and $Q$, respectively. Summing these binomial probabilities gives coverage 0.98658 for the independent-run calculation and 0.99961 for the paired calculation at nominal 99\%. Thus the $\I$ interval can undercover even with perfect within-model independence.

\subsection{A public replay over all 128 budgets}\label{sec:public}

We use the \texttt{deepscaler32k} export associated with \citet{yang2026snapshot}. Its 1,060 questions come from four mathematics benchmarks. Model $A$ is DeepSeek-R1-Distill-Qwen-1.5B and $B$ is DeepScaleR-1.5B-Preview. The export has 128 generations per question and model at temperature 0.6, top-$p$ 0.95 and a 32,768-token limit. Verifier timeouts count as failures. We match by question identifier. Exact checkpoint revisions and generation seeds are unavailable in the export. Its two columns of counts do not document cross-model independence. We report alternative analyses of these same counts, conditional on their respective assumptions. All require the stated within-model sampling law.

\begin{table}[ht]
\centering\small
\caption{Mean accuracy difference and full pointwise 95\% widths. $\C^-$ denotes the paired envelope with no alignment record. The intersection spends $0.05/3$ each on $\I$, pooled CP and two-arm CP. The last row pools the four preceding rows.}\label{tab:public}
\setlength{\tabcolsep}{4pt}
\begin{tabular}{@{}lrrrrrrrr@{}}
\toprule
 & & &\multicolumn{3}{c}{Theorem~\ref{thm:main}} &\multicolumn{2}{c}{CP} &\\
\cmidrule(lr){4-6}\cmidrule(lr){7-8}
Set & $m$ & $\widehat\Delta_1$ & $\I$ & $\C^-$ & $\M$ & Pooled & Two-arm & Intersect.\\
\midrule
AIME 2024      & 30  & .1201 & .0454 & .0564 & .0660 & .0447 & .0689 & .0516\\
AMC 23         & 39  & .1182 & .0368 & .0470 & .0534 & .0392 & .0536 & .0418\\
Gaokao         & 358 & .0558 & .0088 & .0105 & .0126 & .0129 & .0170 & .0100\\
OlympiadBench  & 633 & .0827 & .0080 & .0095 & .0114 & .0097 & .0156 & .0090\\
\midrule
All questions & 1,060 & .0760 & .0059 & .0070 & .0083 & .0075 & .0116 & .0066\\
\bottomrule
\end{tabular}
\end{table}

Across $135{,}680$ attempts per model there are $81{,}965$ successes for $A$ and $92{,}271$ for $B$. The estimated gain in accuracy is 7.60 percentage points. The pointwise 95\% interval is $[0.07302,0.07889]$ under $\I$, $[0.07247,0.07944]$ under $\C$ with the pairing lost, and $[0.07178,0.08013]$ under $\M$. Table~\ref{tab:public} separates precision by source. On AIME, pooled CP is slightly narrower than the interval under $\I$. On AMC the latter is narrower, but the cost of protecting the three-way choice reverses that comparison.

The first negative estimate occurs at $k=22$. At $k=128$, $A$ solves 944 questions at least once and $B$ solves 923. They solve 27 and 21 questions exactly once, respectively. Under $\I$, $\dhat=-21/1{,}060$ and $H=48$, giving a pointwise interval of $[-0.04396,0.00434]$.

Would recovering the draw labels help at this last budget? The two lists of questions solved once are disjoint, so $J=0$ for every alignment. Also $S=T$ at $k=R$, giving $f_k(w)=G_t$ in \eqref{eq:c}. If the draws were paired, every alignment would therefore give $H=12$ and the same pointwise width of 0.06001. The independent width is 0.04830. The two calculations agree on $b^2H=48$, but the finite-sample radius depends on $b$ and $H$ separately.

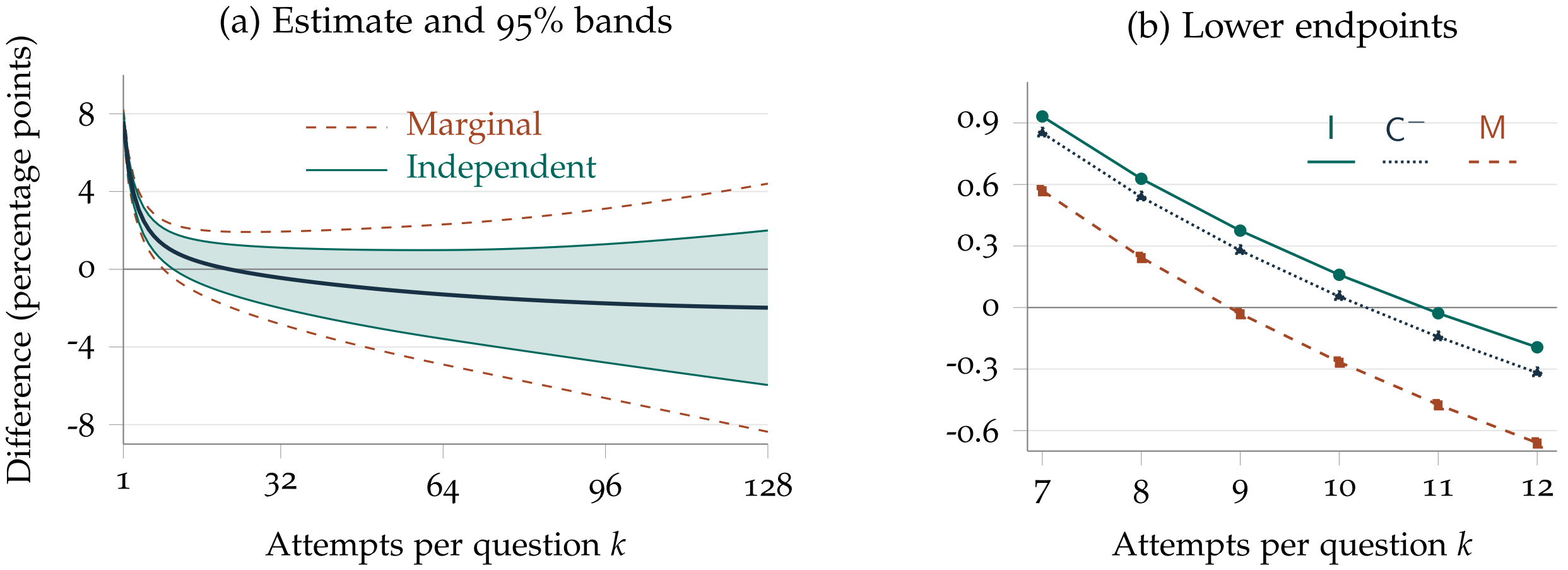
\begin{figure}[t]
\centering
\begin{tikzpicture}
\begin{axis}[bench,width=.505\linewidth,height=5.45cm,
 title={(a) Estimate and 95\% bands},xmin=1,xmax=128,ymin=-9,ymax=10,
 xtick={1,32,64,96,128},ytick={-8,-4,0,4,8},
 xlabel={Attempts per question $k$},ylabel={Difference (percentage points)}]
 \addplot[draw=none,name path=up] table[x=k,y=ihi] {budget.dat};
 \addplot[draw=none,name path=lo] table[x=k,y=ilo] {budget.dat};
 \addplot[fill=accent!18,draw=none] fill between[of=up and lo];
 \addplot[gray,thin] coordinates {(1,0) (128,0)};
 \addplot[rust,semithick,dashed] table[x=k,y=mhi] {budget.dat};
 \addplot[rust,semithick,dashed] table[x=k,y=mlo] {budget.dat};
 \addplot[accent,semithick] table[x=k,y=ihi] {budget.dat};
 \addplot[accent,semithick] table[x=k,y=ilo] {budget.dat};
 \addplot[ink,very thick] table[x=k,y=delta] {budget.dat};
 \node[anchor=west,rust,font=\footnotesize] at (axis cs:54,7.3) {Marginal};
 \node[anchor=west,accent,font=\footnotesize] at (axis cs:54,5.1) {Independent};
 \draw[rust,dashed,semithick] (axis cs:37,7.3)--(axis cs:53,7.3);
 \draw[accent,semithick] (axis cs:37,5.1)--(axis cs:53,5.1);
\end{axis}
\end{tikzpicture}\hfill
\begin{tikzpicture}
\begin{axis}[bench,width=.432\linewidth,height=5.45cm,
 title={(b) Lower endpoints},xmin=6.85,xmax=12.2,ymin=-.7,ymax=1.1,
 xtick={7,8,9,10,11,12},ytick={-.6,-.3,0,.3,.6,.9},xlabel={Attempts per question $k$}]
 \addplot[gray,thin] coordinates {(6.85,0) (12.2,0)};
 \addplot[accent,thick,mark=*,mark size=1.45pt,restrict x to domain=7:12] table[x=k,y=ilo] {budget.dat};
 \addplot[ink,thick,densely dotted,mark=triangle*,mark size=1.8pt,restrict x to domain=7:12] table[x=k,y=clo] {budget.dat};
 \addplot[rust,thick,dashed,mark=square*,mark size=1.3pt,restrict x to domain=7:12] table[x=k,y=mlo] {budget.dat};
 \node[accent,font=\footnotesize] at (axis cs:9.92,0.88) {$\I$};
 \node[ink,font=\footnotesize] at (axis cs:10.68,0.88) {$\C^-$};
 \node[rust,font=\footnotesize] at (axis cs:11.55,0.88) {$\M$};
 \draw[accent,thick] (axis cs:9.68,.71)--(axis cs:10.16,.71);
 \draw[ink,thick,densely dotted] (axis cs:10.44,.71)--(axis cs:10.92,.71);
 \draw[rust,thick,dashed] (axis cs:11.31,.71)--(axis cs:11.79,.71);
\end{axis}
\end{tikzpicture}
\caption{DeepScaleR minus the base model on the fixed set of 1,060 questions. Each band covers the full list $k=1,\ldots,128$ under its own assumptions. Panel (a) shows the estimate in black. Panel (b) uses the same units on a finer scale and adds the envelope for lost pairs ($\C^-$).}\label{fig:curve}
\end{figure}

\newpage
We construct a Bonferroni band over all 128 budgets for each design. The lower endpoint is strictly positive for $k=1,\ldots,10$ under $\I$ and under $\C$ with lost pairs. Under $\M$ the range is $1,\ldots,8$ (Figure~\ref{fig:curve}). At $k=9$, for example, the lower endpoints are $0.00375$, $0.00278$ and $-0.00030$, respectively. No upper endpoint is negative. Pointwise intervals under $\I$ have positive lower endpoints through $k=13$. With simultaneous protection over just the first 64 budgets the corresponding range ends at 11. These are separate calculations. A list chosen after inspecting the results does not inherit the guarantee for a fixed list.

\citet{yang2026when} studies a different source of variation using a prompt-level multiplier procedure. The corresponding public example reports negative upper endpoints for $k=61,\ldots,128$ in its population analysis. Our calculation holds the questions fixed and pays for simultaneous coverage by a union bound. Its failure to certify a loss does not establish that the loss is absent or invalidate a result for a population of questions.

Figure~\ref{fig:width}(b) isolates a feature of the proof. For $2k\le R$, replace $\nu$ by $\lfloor R/k\rfloor$ in both $H$ and the denominator of the radius, holding the estimate and inversion fixed. This gives a conservative comparison since \eqref{eq:inf} makes the radius decrease as $\nu$ increases with $H/\nu$ fixed. At $k=42$ and 43 the rounded calculation gives widths 0.02285 and 0.02896. With fractional weights they are 0.02264 and 0.02291. The larger jump comes from rounding.

From $k=64$ to $65$ we cross the threshold for unbiased variance estimation in Proposition~\ref{prop:threshold}. The width under $\I$ changes from 0.02819 to 0.02842. At 65 only one disjoint block fits, leaving 63 draws per question and model unused. The mean pooled CP width rises from 0.06065 to 0.08602 (Table~\ref{tab:block}). The counts were available during method development. These comparisons are descriptive.

\clearpage
\section{What to release}\label{sec:end}

Release the attempt and success counts for each question and model. Describe how randomness was shared across models and questions. If attempts were paired, include the joint failure count. These fields answer different questions. Replication measures within-question variation. The sampling description determines which uncertainties can be combined independently. The joint count allows a reader to recover the benefit of actual pairing without the underlying answers.

Even if the only reported score is whether a model ever solved a question, retain the success count. The difference between one success and two can disappear entirely from the score and remain central to its error bar.

\paragraph{Data and code.}
The Python module \texttt{pbd\_pcva.py} requires only the standard library. The ancillary scripts reproduce the numerical results and figure data and check the combinatorial formulae. The public counts and their license come from the
\href{https://github.com/cafferychen777/passk-inference/tree/ac7c3fc58d5e325447607e778bdcbc897182cf7e/examples/deepscaler32k}{\texttt{passk-inference} example at revision \texttt{ac7c3fc}}. The data release identifies the first preprint version \citep{yang2026snapshot}. We cite the subsequent version separately for the inferential comparison \citep{yang2026when}.

\paragraph{Use of AI.}
AI assistants contributed to the mathematical development, literature checks, implementation, numerical verification and drafting of this manuscript. The author is responsible for its contents.

\appendix
\section{When variance adaptation changes the width}\label{app:width}

Consider $k=1$, $R\ge2$ under $\I$ in a sequence of benchmarks. Write $N=mR$, $\bar p_a=m^{-1}\sum_j p_{ja}$, $\bar p=(\bar p_A+\bar p_B)/2$,
\[
 V_w=\frac1m\sum_{j,a}p_{ja}(1-p_{ja}),\qquad v=\bar p(1-\bar p).
\]
Let $z_\beta$ denote the $\beta$ quantile of a standard normal variable. For positive quantities write $X\sim_p y$ when $X/y\to1$ in probability.

\begin{proposition}\label{prop:width}
Fix $0<\alpha\le1/2$. If $NV_w\to\infty$ and $\Delta_1$ stays bounded away from $-1$ and $1$, the full widths of the independent interval and pooled CP satisfy
\begin{align*}
 W_{\I}&\sim_p 2\sqrt{2L V_w/N},\\
 W_{\rm pool}&\sim_p z_{1-\alpha/2}\sqrt{2(1-\Delta_1^2)/N}.
\end{align*}
If $Nv\to\infty$ and $|\Delta_1|=o(v)$, then the two-arm CP width satisfies
\[
 W_{\rm two}\sim_p 4z_{1-\alpha/4}\sqrt{v/N}.
\]
\end{proposition}
\begin{proof}
For the first assertion $\mu=NV_w=\E H$. Equation~\eqref{eq:invert} shows that $(1-H/\mu)_+$ converges to zero in probability. It is bounded by one, so its expectation tends to zero. Since $\E(H/\mu)=1$, the positive excess has the same expectation. Consequently $H/\mu\to1$ in probability, as does $U(H)/\mu$. Equation~\eqref{eq:bennett} gives $r(V,L)\sim\sqrt{2VL}$ as $V\to\infty$. The estimator has variance $V_w/N$, so clipping is asymptotically inactive.

For a CP calculation on $n$ independent trials with average success probability $\pi$, the variance of their observed fraction $\widehat\pi$ is at most $\pi(1-\pi)/n$. When $n\pi(1-\pi)\to\infty$,
$\widehat\pi-\pi=o_p(\pi(1-\pi))$. Inverting binomial tails at two-sided error $\eta$ gives width asymptotic in probability to $2z_{1-\eta/2}\sqrt{\pi(1-\pi)/n}$. For any sequence of observed fractions $y$ with $ny(1-y)\to\infty$, evaluate the tails at $y+c\sqrt{y(1-y)/n}$ for fixed $c$. The binomial variance is asymptotic to $ny(1-y)$ and the standardized cutoff tends to $-c$. The binomial central limit theorem and monotonicity bracket each endpoint by taking $c$ just above and below the corresponding signed quantile. These brackets hold uniformly for $y(1-y)\ge\pi(1-\pi)/2$, since any violating subsequence would satisfy the same limit. This set contains $\widehat\pi$ with probability tending to one.

Use $n=2N$ and $\pi=(1+\Delta_1)/2$ for pooled CP, then multiply the width by two. For two-arm CP the widths add. The relative condition on $\Delta_1$ implies $\bar p_a(1-\bar p_a)/v\to1$ in both arms. Set $\eta=\alpha/2$ for each.
\end{proof}

At 95\% confidence the leading widths for $\I$ and pooled CP agree when $V_w=z_{0.975}^2(1-\Delta_1^2)/(4\log60)$, about $0.235(1-\Delta_1^2)$. This comparison is asymptotic. For the two-arm calculation, requiring merely $\Delta_1\to0$ can change the leading constant. If $\bar p_A=0$ and $\bar p_B=2/\sqrt N$, the zero arm contributes only $O(N^{-1})$ to the width. The ratio to the last display in Proposition~\ref{prop:width} tends to $1/\sqrt2$.

For a finite example, let $m=1{,}000$ and $R=128$. In one table the observed success counts are $(0,2)$ on half the questions and $(2,0)$ on the other half. In another they are $(0,2)$ everywhere. Both have $N\widehat{\bar p}(1-\widehat{\bar p})=992.1875$ with $\widehat{\bar p}=(C_A+C_B)/(2N)$. The independent width is 0.002078 in both. The two-arm CP width changes from 0.002222 to 0.001596. A threshold based on the pooled number alone would miss this reversal.

\section{Block comparison and reproduction details}\label{app:repro}

Table~\ref{tab:block} compares pointwise widths on the public counts at selected budgets. Each block procedure uses $\lfloor128/k\rfloor$ blocks per question in each model. We average its width over 25 uniform placements of successes conditional on the counts, using the same placement for all $k$ in a repetition. We average widths only. The coverage statements in Section~\ref{sec:cp} concern one random placement together with the original data.

\begin{table}[ht]
\centering\small
\caption{Full pointwise 95\% widths for all 1,060 questions. Compare the independent column $\I$ with either block method. For $\C^-$ or $\M$, only the two-arm block comparison is guaranteed under the same assumptions.}\label{tab:block}
\begin{tabular}{@{}rrrrrrr@{}}
\toprule
& &\multicolumn{3}{c}{All subsets}&\multicolumn{2}{c}{Disjoint blocks, mean CP width}\\
\cmidrule(lr){3-5}\cmidrule(lr){6-7}
$k$ & Blocks & $\I$ & $\C^-$ & $\M$ & Pooled & Two-arm\\
\midrule
  1 &128 & .00587 & .00697 & .00835 & .00751 & .01164\\
  8 &16  & .01079 & .01166 & .01565 & .02134 & .02780\\
 16 &8   & .01423 & .01572 & .02092 & .03022 & .03735\\
 32 &4   & .01974 & .02262 & .02954 & .04280 & .05028\\
 64 &2   & .02819 & .03400 & .04319 & .06065 & .06766\\
 65 &1   & .02842 & .03433 & .04358 & .08602 & .09629\\
 96 &1   & .03708 & .04585 & .05749 & .08601 & .09334\\
128 &1   & .04830 & .06001 & .07506 & .08601 & .09102\\
\bottomrule
\end{tabular}
\end{table}

At $k=65$ the partition drops 63 draws per question. Even at $k=128$, where it uses every draw, it reduces each model's record to a single bit per question. The singleton calculation still uses the distinction between one success and several. Section~\ref{sec:sparse} gives an example where two-arm CP is narrower.

\newpage
For Table~\ref{tab:sparse}, let $i,j$ be the two random success counts of $B$ and let $g$ be zero or four. The observed difference and variance statistic are
\[
 \widehat\Delta_1=(4g+i+j)/400,\qquad H=\{i(4-i)+j(4-j)\}/3 .
\]
Each cell has mass $\binom4i\binom4j(0.12)^{i+j}(0.88)^{8-i-j}$. The directional CP calculation has $4g+i+j$ wins for $B$ and none for $A$. The two-arm and pooled procedures use counts $(196,196+4g+i+j)$ and $400+4g+i+j$, respectively. Coverage sums the masses of cells whose interval contains $(g+0.24)/100$. All probabilities are obtained by finite summation, with the interval endpoints evaluated numerically.

For the public replay the files \texttt{base.jsonl} and \texttt{rl.jsonl} are verified against their export hashes. Each row contains the question identifier, source, successes and number of attempts. No responses are regenerated. Run \texttt{python3 reproduce.py} in the ancillary directory to reproduce the calculations, including the block comparison (seed 20261216). The two figures use the resulting tables of endpoints and widths. The companion checks enumerate feasible paired counts for $1\le R\le15$ and compare the formula to direct subset averages for $R\le8$. These checks concern the implementation. The interval guarantee follows from the probability bounds in Sections~\ref{sec:var} and \ref{sec:paired}.

\bibliographystyle{aea}
\bibliography{references}
\end{document}